\documentclass[letterpaper, 10 pt, conference]{ieeeconf}  % Comment this line out if you need a4paper

\IEEEoverridecommandlockouts                              % This command is only needed if 
\usepackage{url}
\usepackage{cite}
\usepackage{graphicx}
\usepackage{amsmath,amssymb,amstext,bm}
\usepackage{subcaption}

\usepackage{caption}
\usepackage{tabularx}

\usepackage{stfloats} 
\usepackage{booktabs}

\usepackage{siunitx}
\usepackage{dsfont} 

\newcolumntype{L}{>{\raggedright\arraybackslash}X} % Left-aligned wrapping column
\newcolumntype{C}{>{\centering\arraybackslash}X}   % Centered wrapping column

\usepackage{ifthen}
\newboolean{PrintVersion}
\setboolean{PrintVersion}{false} 

\usepackage[pagebackref=false]{hyperref}

\hypersetup{
    plainpages=false,       % needed if Roman numbers in frontpages
    unicode=false,          % non-Latin characters in Acrobat’s bookmarks
    pdftoolbar=true,        % show Acrobat’s toolbar?
    pdfmenubar=true,        % show Acrobat’s menu?
    pdffitwindow=false,     % window fit to page when opened
    pdfstartview={FitH},    % fits the width of the page to the window
    pdftitle={Generalist\ Humanoid\ Skateboard\ Tricks},    % title: CHANGE THIS TEXT!
    pdfauthor={William Thibault, William Melek, Katja Mombaur},    % author: CHANGE THIS TEXT! and uncomment this line
    pdfnewwindow=true,      % links in new window
    colorlinks=true,        % false: boxed links; true: colored links
    linkcolor=blue,         % color of internal links
    citecolor=green,        % color of links to bibliography
    filecolor=magenta,      % color of file links
    urlcolor=cyan           % color of external links
}
\ifthenelse{\boolean{PrintVersion}}{   % for improved print quality, change some hyperref options
\hypersetup{	% override some previously defined hyperref options
    citecolor=black,%
    filecolor=black,%
    linkcolor=black,%
    urlcolor=black}
}{} % end of ifthenelse (no else)

\usepackage{graphicx}
\usepackage{booktabs}
\usepackage{amssymb}
\usepackage{pifont}
\usepackage[table]{xcolor}
\usepackage{tikz}
\usetikzlibrary{positioning,arrows.meta,fit,backgrounds,calc}
\usepackage{pgfplots}
\pgfplotsset{compat=1.17}

\definecolor{trickOllie}{HTML}{1B9E77}
\definecolor{trickKickflip}{HTML}{7570B3}
\definecolor{trickManual}{HTML}{A6761D}
\definecolor{trickShoveit}{HTML}{E7298A}
\definecolor{priv}{HTML}{C0504D}
\definecolor{robot}{HTML}{2C6FBB}
\definecolor{stagebg}{HTML}{F2F2F2}

\tikzset{
  framelabel/.style={font=\fontsize{5.5}{6}\selectfont, text=white, fill=black,
                     fill opacity=0.55, text opacity=1, inner sep=1pt},
}

\usepackage{xcolor}   % preamble
\definecolor{stCrouch}{HTML}{2C6FBB}\definecolor{stPop}{HTML}{E08E0B}
\definecolor{stAir}{HTML}{C0504D}\definecolor{stLand}{HTML}{3A923A}\definecolor{stRide}{HTML}{8C8C8C}

\title{\LARGE \bf
Proprioceptive Generalist Humanoid Skateboarding Trick Lines Distilled from Reference-Free Specialist RL Trick Policies
}
\author{William Thibault$^{1}$, William Melek$^{1,\dagger}$, Katja Mombaur$^{2,3,\dagger}$
\thanks{$^{1}$William Thibault and William Melek are with the Department of Mechanical and Mechatronics Engineering, University of Waterloo, Waterloo, Canada
        {\tt\small \{wcthibau, wmelek\}@uwaterloo.ca}}%
\thanks{$^{2}$Katja Mombaur is with the Institute of Anthropomatics and Robotics (IAR), Optimization and Biomechanics for Human-Centred Robotics, Karlsruhe Institute of Technology (KIT), Karlsruhe, Germany
        {\tt\small katja.mombaur@kit.edu}}%
\thanks{$^{3}$Katja Mombaur is also with the Department of Systems Design Engineering, CERC Human-Centred Robotics and Machine Intelligence, University of Waterloo, Waterloo, Canada
        {\tt\small kmombaur@uwaterloo.ca}}%
\thanks{$^{\dagger}$Equal advising}
}
\begin{document}
\bstctlcite{IEEEexample:BSTcontrol}

\maketitle

\thispagestyle{empty}
\pagestyle{empty}
%%%%%%%%%%%%%%%%%%%%%%%%%%%%%%%%%%%%%%%%%%%%%%%%%%%%%%%%%%%%%%%%%%%%%%%%%%%%%%%%
\begin{abstract}
Whole-body loco-manipulation for humanoid robots is becoming more complex with the advancement of the technical skills that can be produced. Performing skateboard tricks is one case where the robot must manipulate a skateboard, which is articulated and unactuated, with the feet through a series of unilateral contacts while maintaining balance. However, complex trick like those performed by human skateboarders on humanoid robots remains an active area of study, particularly for continuous, chained trick sequences. This work develops a pipeline for performing airborne and ground-based skateboard trick sequences, otherwise known as trick lines. The pipeline consists of a reference-free approach to teaching specialist reinforcement learning (RL) policies for ollies, kickflips, pop shove-its and manuals using a state machine and contact stage rewards approach, followed by a Teacher-Student distillation stage with behaviour cloning and DAgger to distill the tricks into a proprioceptive generalist policy that facilitates riding the trick lines. The proposed causal transformer generalist is compared with a history-multilayer perceptron (history-MLP)  for a variety of history windows as well as a sequenced specialist reference. Using detailed modelling and high-fidelity MuJoCo simulations, both the tricks and trick lines are demonstrated on the Unitree G1 robot.
\end{abstract}
%%%%%%%%%%%%%%%%%%%%%%%%%%%%%%%%%%%%%%%%%%%%%%%%%%%%%%%%%%%%%%%%%%%%%%%%%%%%%%%
\section{INTRODUCTION}
\begin{figure}[htbp]
    \includegraphics[width=\columnwidth,trim={0 3cm 0 3cm},clip]{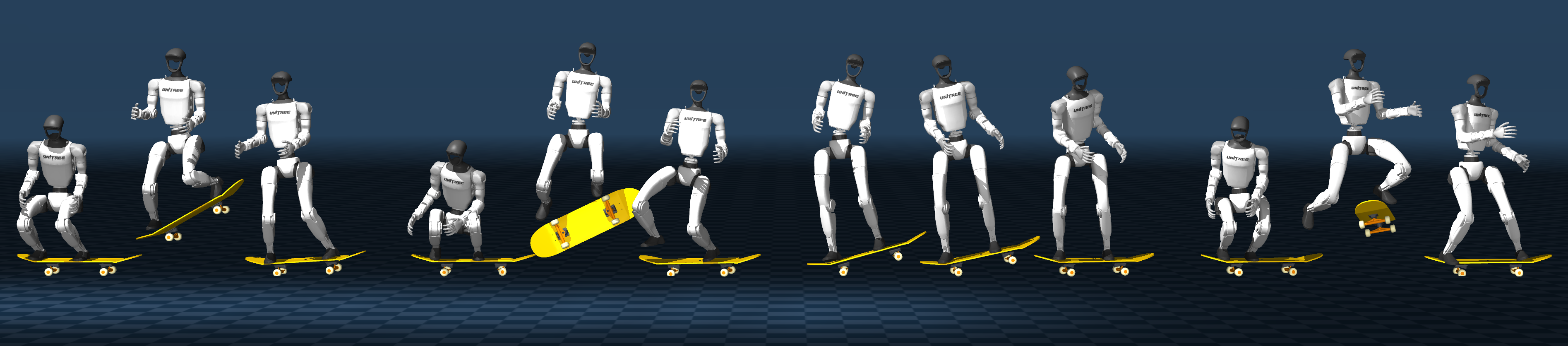}\\[2pt]
    \includegraphics[width=0.495\columnwidth,trim={0 3cm 0 3cm},clip]{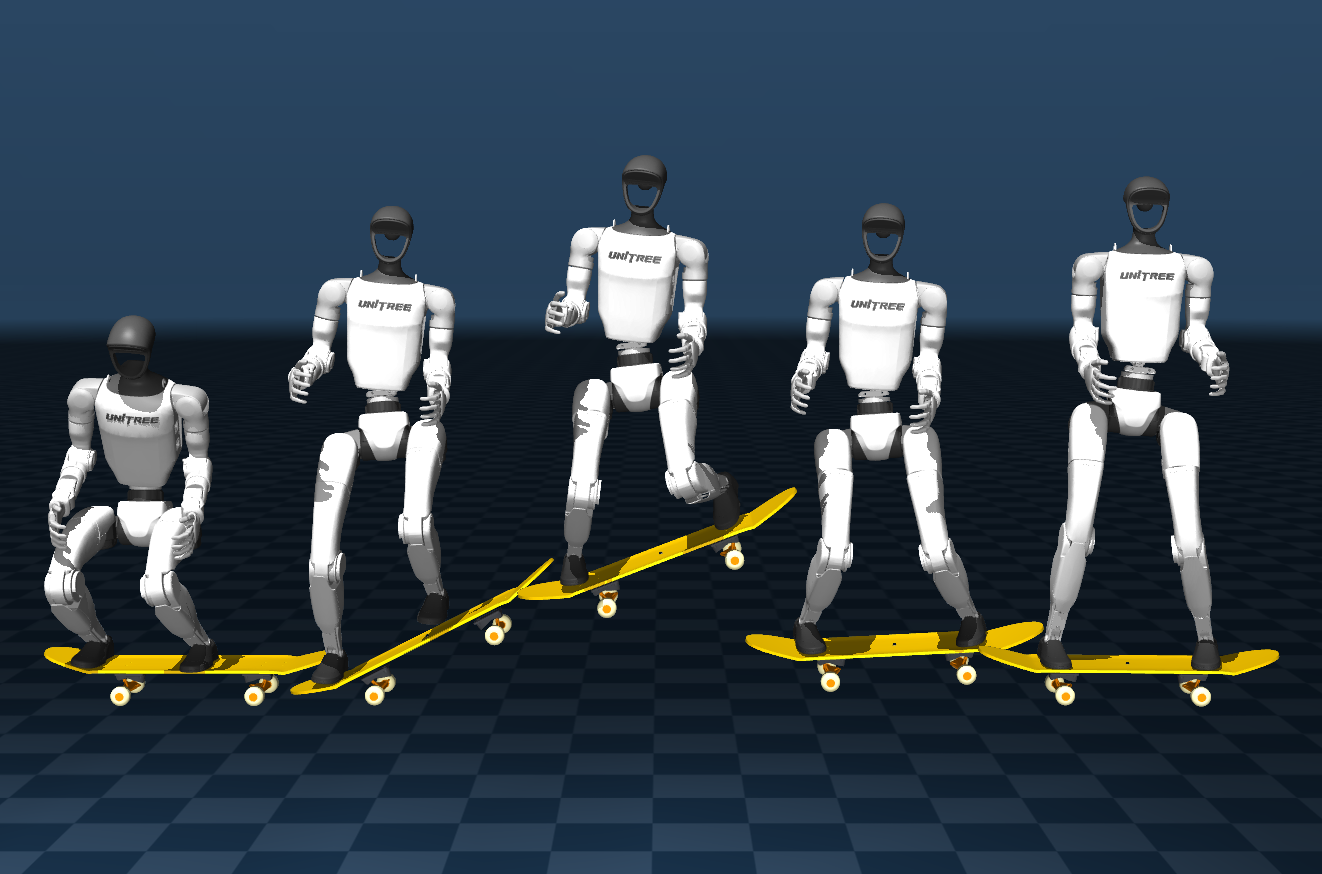}\hfill
    \includegraphics[width=0.495\columnwidth,trim={0 3cm 0 3cm},clip]{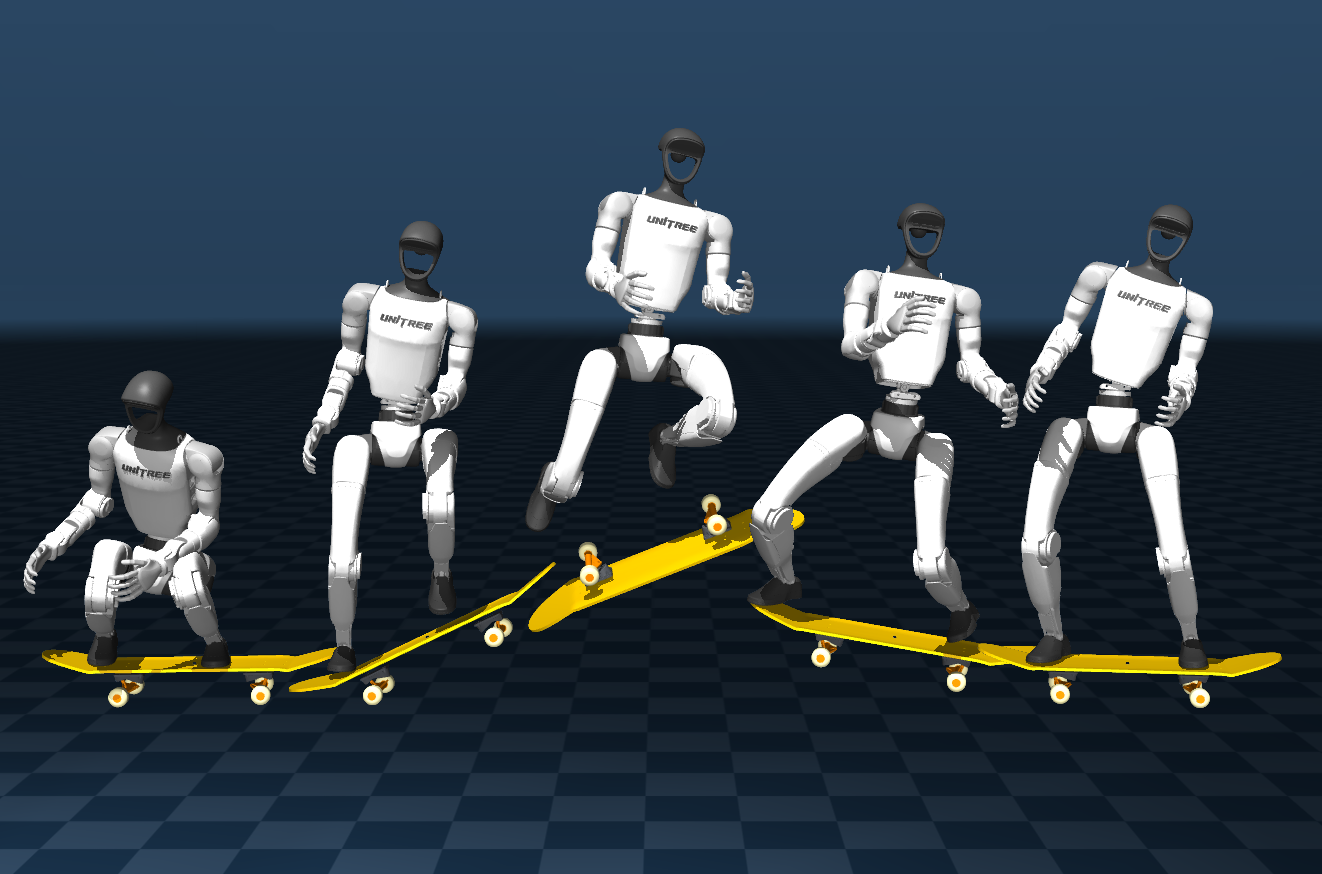}\\[2pt]
    \includegraphics[width=0.495\columnwidth,trim={0 3cm 0 3cm},clip]{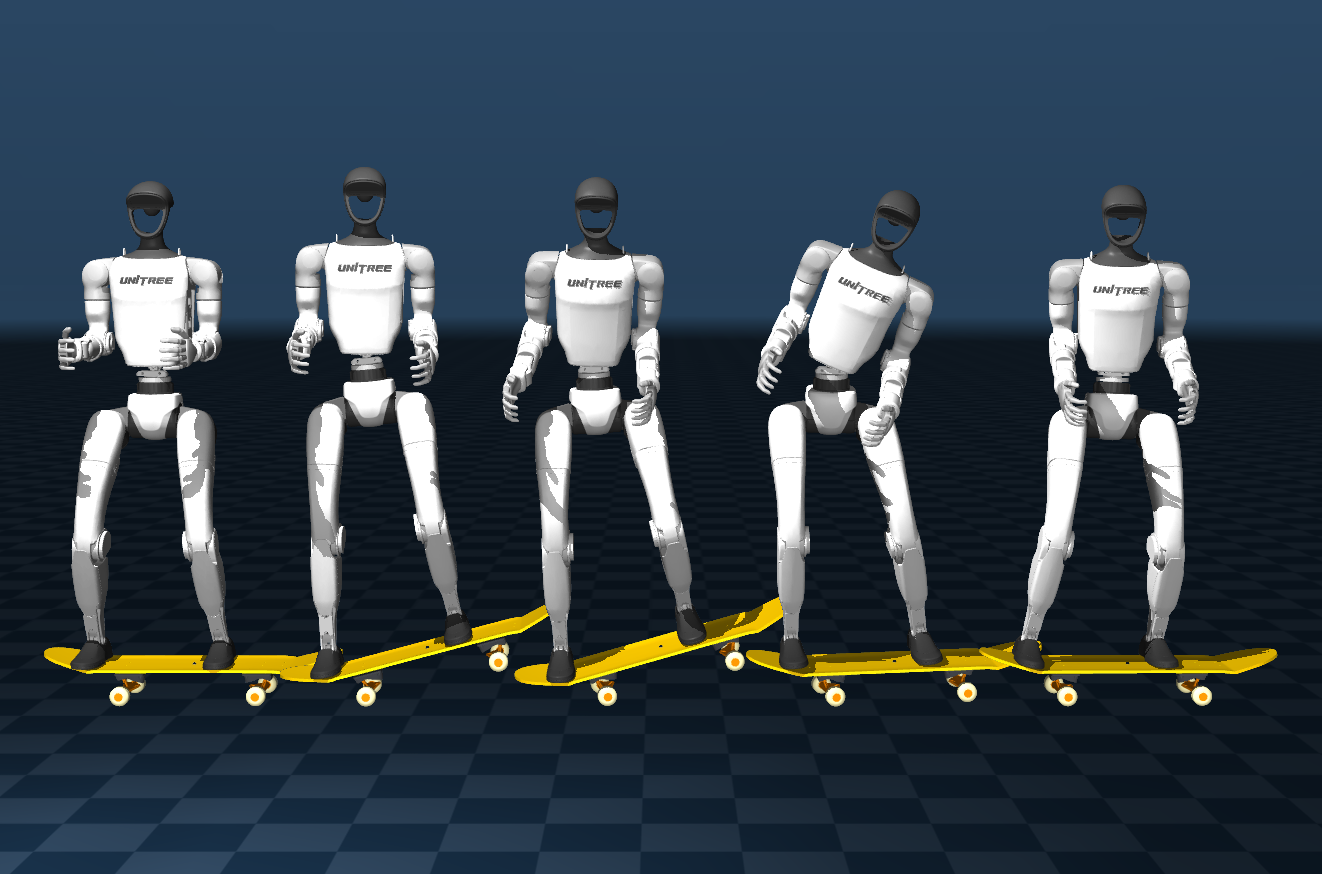}\hfill
    \includegraphics[width=0.495\columnwidth,trim={0 3cm 0 3cm},clip]{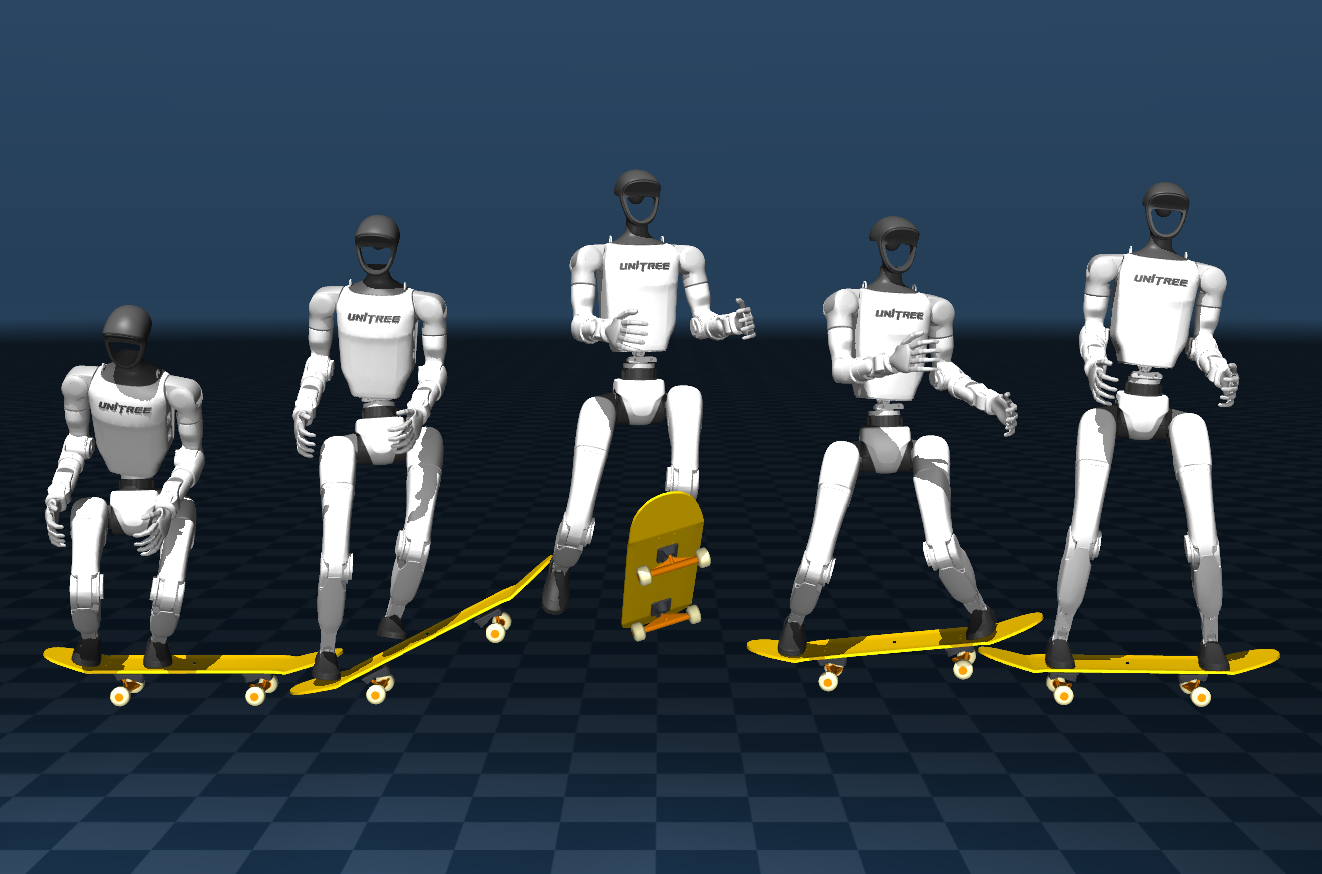}
    \caption{Generalist transformer line of ollie, kickflip, manual and pop shove-it (top), and specialist motions for the ollie, kickflip, manual, and pop shove-it (bottom, left to right) as described in \autoref{fig:specialists}.}
    \label{fig:line_and_specialist_motions}
\end{figure}
Humanoid robots have been previously shown to perform highly technical and dynamic motions including parkour \cite{zhuang2023}, acrobatics \cite{liao2025}, and dancing \cite{wang2025}. These motions happen either on the ground or in the air with only the robot's body requiring control. Skateboarding tricks have another layer of complexity: to achieve flight and balance for a skateboard that is not actuated but that must be articulated by a whole-body motion for a sequence of unilateral, intermittent contacts. Previously, humanoid robots have shown simple ground skateboard motions in simulation using reinforcement learning (RL) with periodic reward formulations for pushing at a given velocity \cite{thibault2024}. Another study showed lean steering and mounting using a hybrid-phase model and adversarial motion priors (AMP) for stylistic pushing with a G1 from sim to real \cite{han2026}. However, translating skateboarding tricks to humanoid robots beyond core locomotion remains an open area of research due to the complex contact sequence, with early results of single tricks only recently emerging \cite{bhatt2026a}. Chaining tricks into a continuous sequence, also known as lines, that are commonly performed by human skateboarders remains unaddressed. While motion capture and videos can be sources of data for skateboarding tricks, robot-scale versions do not exist and the board pose cannot be seen or sensed precisely enough. In this work, reference-free RL trick specialists are formulated with transition fine-tuning and distillation into a causal transformer for a proprioceptive, generalist policy to ride full trick lines in MuJoCo simulations as shown in \autoref{fig:line_and_specialist_motions}. Skateboard trick lines involve challenging board manoeuvres that require learning the contact behaviour of the articulated and unactuated skateboard through proprioception, abilities shared with advanced humanoid loco-manipulation. The complexity of these behaviours presents a highly challenging set of motions, which this pipeline was carefully designed to handle through the multi-stage learning approach.
The contributions of this work are as follows:
\begin{itemize}
    \item A pipeline for developing a sequence of complex skateboard tricks simulating the actual physics of a skateboard for these motions.
    \item A reference-free, contact stage-based trick reward formulation for humanoid robot RL skateboard tricks including ollies, pop shove-its, kickflips, and manuals.
    \item Transitioning between tricks for a chained sequence of tricks through fine-tuning specialist trick policies on a dataset of the landings for direct state handoffs to the next trick in the sequence.
    \item A proprioceptive generalist skateboard trick policy using a causal transformer that contains no privileged board or simulation observations via Teacher-Student behaviour cloning and DAgger on full trick sequences.
    \item A comparison of the transformer to a history-MLP over history windows of 2 to 64 steps where the transformer outperforms the history-MLP with fewer parameters.
\end{itemize}
%%%%%%%%%%%%%%%%%%%%%%%%%%%%%%%%%%%%%%%%%%%%%%%%%%%%%%%%%%%%%%%%%%%%%%%%%%%%%%%
\section{Related Work}
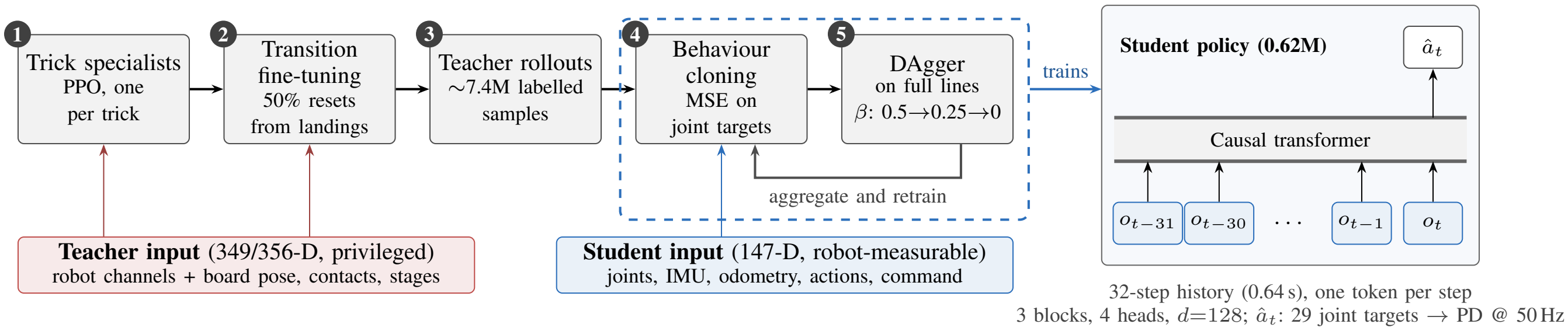
\begin{figure*}[t]
\centering
\resizebox{\textwidth}{!}{%
\begin{tikzpicture}[
  font=\footnotesize,
  >={Stealth[length=4pt]},
  stage/.style={draw=black!70, rounded corners=2pt, fill=stagebg, align=center,
                minimum height=13mm, text width=19mm, inner sep=2pt},
  tag/.style={font=\scriptsize\bfseries, circle, fill=black!75, text=white, inner sep=0.6pt, minimum size=3.2mm},
  blk/.style={draw=black!70, rounded corners=2pt, align=center, inner sep=2pt,
              minimum height=5mm},
  note/.style={font=\scriptsize, align=center, text=black!75},
]
\node[stage] (s1) {Trick specialists\\[-1pt]\scriptsize PPO, one per trick};
\node[stage, right=4mm of s1] (s2) {Transition\\fine-tuning\\[-1pt]\scriptsize 50\% resets from landings};
\node[stage, right=4mm of s2] (s3) {Teacher rollouts\\[-1pt]\scriptsize $\sim$7.4M labelled samples};
\node[stage, right=4mm of s3] (s4) {Behaviour\\cloning\\[-1pt]\scriptsize MSE on joint targets};
\node[stage, right=4mm of s4] (s5) {DAgger\\[-1pt]\scriptsize on full lines\\$\beta$: 0.5$\to$0.25$\to$0};
\foreach \i in {1,...,5}{\node[tag] at (s\i.north west) {\i};}
\foreach \a/\b in {s1/s2,s2/s3,s3/s4,s4/s5}{\draw[->,thick] (\a) -- (\b);}
\draw[->,thick,black!70] ([xshift=4mm]s5.south) -- ++(0,-4mm) coordinate (loopbot) -| node[note,pos=0.25,below]{aggregate and retrain} ([xshift=4mm]s4.south);
\node[blk, draw=priv, fill=priv!12, text width=53mm, anchor=north west] (tin) at ($(s1.south west)+(0,-11mm)$)
  {\textbf{Teacher input} (349/356-D, privileged)\\[-1pt]\scriptsize robot channels + board pose, contacts, stages};
\node[blk, draw=robot, fill=robot!10, text width=53mm, anchor=north east] (sin) at ($(s5.south east)+(0,-11mm)$)
  {\textbf{Student input} (147-D, robot-measurable)\\[-1pt]\scriptsize joints, IMU, odometry, actions, command};
\draw[->,priv!80!black] (s1.south |- tin.north) -- (s1.south);
\draw[->,priv!80!black] (s2.south |- tin.north) -- (s2.south);
\draw[->,robot] (s4.south |- sin.north) -- (s4.south);
\coordinate (grpbot) at ($(loopbot)+(0,-3.2mm)$);
\node[draw=robot, dashed, thick, rounded corners=3pt, fit=(s4)(s5)(grpbot), inner sep=1.8mm] (grp) {};
\begin{scope}[shift={($(s5.east)+(16mm,6mm)$)},
  tok/.style={draw=robot, fill=robot!10, rounded corners=2pt, inner sep=2pt, minimum width=7mm, minimum height=5mm, font=\scriptsize}]
  \draw[black!60, fill=robot!4, rounded corners=2pt] (-5.5mm,-27mm) rectangle (39.5mm,4mm);
  \node[font=\scriptsize\bfseries, anchor=west] at (-4.5mm,-1mm) {Student policy (0.62M)};
  \coordinate (polW) at (-5.5mm,-6mm);
  \foreach \k/\lab in {0/{t{-}31},1/{t{-}30},3/{t{-}1},4/{t}}{
    \node[tok] (o\k) at (\k*8.5mm,-22mm) {$o_{\lab}$};}
  \node at (2*8.5mm,-22mm) {$\cdots$};
  \coordinate (bandL) at (-4mm,-12mm);
  \coordinate (bandR) at (38mm,-12mm);
  \fill[stagebg] ($(bandL)+(0,-2.6mm)$) rectangle ($(bandR)+(0,2.6mm)$);
  \draw[very thick, black!60] ($(bandL)+(0,2.6mm)$) -- ($(bandR)+(0,2.6mm)$);
  \draw[very thick, black!60] ($(bandL)+(0,-2.6mm)$) -- ($(bandR)+(0,-2.6mm)$);
  \node[font=\scriptsize] at ($(bandL)!0.5!(bandR)$) {Causal transformer};
  \coordinate (bandbot) at (0,-14.6mm);
  \coordinate (bandtop) at (0,-9.4mm);
  \foreach \k in {0,1,3,4}{\draw[->] (o\k.north) -- (o\k.north |- bandbot);}
  \node[draw=black!70, fill=white, rounded corners=2pt, inner sep=2pt, minimum width=7mm, minimum height=5mm, font=\scriptsize](ahat) at (4*8.5mm,-1mm) {$\hat a_t$};
  \draw[->] (o4.north |- bandtop) -- (ahat.south);
  \node[note, anchor=north] at (17mm,-28mm)
        {32-step history (0.64\,s), one token per step\\
         3 blocks, 4 heads, $d{=}128$;\ $\hat a_t$: 29 joint targets $\to$ PD @ 50\,Hz};
\end{scope}
\draw[->,thick,robot] (grp.east |- s5) -- node[note, above, text=robot!80!black]{trains} (polW);
\end{tikzpicture}%
}
\caption{The training pipeline: privileged trick specialists are fine-tuned to start from each other's landings, then distilled by behaviour cloning and DAgger into one causal transformer that sees only robot-measurable channels over a 32-step history.}
\label{fig:pipeline}
\end{figure*}
\label{sec:related_work}
With the advent of more affordable, highly dynamic robots like the Unitree G1, more work has begun to explore tasks involving skateboarding or passive wheeled locomotion. Early simulation work on skateboarding was presented on a REEM-C using massively parallel RL to learn a cyclic push and glide setup on a skateboard where contact and flight phases were rewarded to create periodic motion in simulation \cite{thibault2024}. HUSKY demonstrated both a G1 robot pushing on a skateboard and lean steering that included mounting and dismounting the skateboard with physics-based steering and pushing using AMP that were generated from human reference motions \cite{han2026}. A G1 robot was also shown to mount a skateboard using only joint proprioception in Bhatt et al. among other blind, whole-body skills like football trapping and suitcase lifting \cite{bhatt2026}. Skateboarding has also been of interest for quadrupeds: a belly camera for positioning has been used for phase-aware learning for distinct pushing, riding and steering phases \cite{yoon2026}, and mounting a skateboard has been achieved using reverse curriculum learning in simulation\cite{belov2025}. Other works have included humanoid roller skating \cite{marot2026,cheng2026} and passive wheeled skating on quadrupeds \cite{wang2026}. Advancements have been made with passive wheeled locomotion and skateboarding, and individual tricks are beginning to be explored through reference motion imitation \cite{bhatt2026a}. However, performing complex contact manoeuvres like those needed for flight-based (ollies, pop shove-its, and kickflips) and ground-based tricks (manuals) without references, much less the ability to complete trick lines with a single policy, remains a gap in humanoid skateboarding abilities.

Many foundational works have leveraged reference motions that were used to develop robot or character skills like the acrobatic skills of DeepMimic that used motion imitation objectives to track poses, velocities and end effectors in simulation \cite{peng2018}. AMP allowed for simulation motions to obtain stylized behaviours from references while still achieving the task objective which led to more human-like motions \cite{peng2021}. Other simulation works have used scheduled control fragments for character motions including skateboarding and balancing on a ball \cite{liu2017} or offline optimized controllers for character bicycling \cite{tan2014}.

In contrast, other works do not use reference motions and instead have specific reward formulations that help achieve the desired behaviour. In Siekmann et al. a periodic reward formulation was used for contact and flight phases that allowed Cassie to achieve a variety of gaits such as hopping, skipping and running \cite{siekmann2021}. Another reward structure known as a reward machine facilitates the learning of complex tasks through a finite-state reward structure that helps expose the structure of the task \cite{toroicarte2022}. Real-world quadrupeds have shown a variety of agile parkour behaviours can be trained with reward-only formulations \cite{zhuang2023,cheng2024}.

A useful technique for learning complex behaviours can involve learning using a privileged teacher, then distilling it into a simpler student to allow for observations that would not otherwise be available to a robot outside of simulation to be used for learning the initial policy \cite{chen2019, lee2020}. These student policies instead rely on observations only available to the robot such as historical proprioception. As an alternative to a student with history, an estimator can be used, such as the adaptation module used in Kumar et al. \cite{kumar2021}. Teacher-Student methods have also been used to distill multiple tasks into a single student policy \cite{rusu2016}. DAgger, a data aggregation technique, can be an important part of the distillation process such as when fixing the error that develops in behaviour cloning (BC) \cite{ross2011}. In the case of humanoid parkour on a real Unitree H1, multiple specialist policies were distilled into a single vision policy using DAgger \cite{zhuang2024}.

Sequence models for control such as transformers have become a popular approach for learned motions that make use of history. For example, a causal transformer was used for controlling the Digit humanoid on a variety of terrain \cite{radosavovic2024,radosavovic2024a}. In Caluwaerts et al. \cite{caluwaerts2023} specialist locomotion policies for a quadruped are learned then distilled into a generalist locomotion transformer to run a dog agility course. In a similar manner, a whole-body controller is developed for the G1 humanoid by distilling expert policies into a single transformer followed by a final DAgger stage \cite{wang2025}. An alternative to a transformer for distillation is a mixture of experts (MoE), as used for a variety of locomotion skills as distilled for the G1 robot \cite{zhao2026}. Masking techniques have also been shown to be useful for distilling multiple behaviours \cite{he2025, tessler2024}.

These works do not address skateboard trick lines well. The periodic reward formulations \cite{thibault2024,siekmann2021} with fixed phase clocks require cyclic motions; however, the tricks are aperiodic with timings that may vary at each attempt and include flight behaviours. While reference motion techniques \cite{peng2018,peng2021} are convenient for many dynamic motions, motion references for skateboard tricks do not exist at the robot scale and would require capturing the motion of the board. Tracking a motion reference succeeds best near the initial state of the reference motions \cite{bhatt2026a}, which does not lend itself well to chaining tricks when landings vary. Approaches for distilling expert policies \cite{rusu2016} and developing multi-task generalists \cite{caluwaerts2023,wang2025,zhao2026} exist but do not solve handoffs between the skills when performed in succession without resets. In this work, specialist trick policies use event-based contact stages with trick-based rewards rather than references with a transition fine-tuning stage followed by DAgger for the generalist on full trick lines to train the handoffs.
\section{System Overview and Modelling}
In order to accomplish the trick line skateboarding motions, this work uses a five-stage pipeline that consists of 1) training a specialist policy for each trick, 2) fine-tuning the policies on a dataset of trick landings as initial joint and foot positions, 3) collecting a dataset of specialist policy rollouts, 4) Teacher-Student BC to distill the privileged data to a proprioceptive generalist policy and 5) DAgger to improve the generalist performance on riding the trick lines. This pipeline is summarized in \autoref{fig:pipeline}.
\subsection{Simulation Environment and Skateboard Modelling}
\label{subsec:sim_model}
The simulation environment used in this work is MuJoCo Warp as exposed in the MuJoCo Playground RL framework \cite{zakka2025}. For all policies, the simulation physics step of 0.625 ms (1600 Hz) was used. This high frequency simulation is required for good identification of the board's motion, particularly with fast contacts like when the board strikes the ground during the pop stage of tricks. The robot used in the simulations is the Unitree G1 with a 6 degree of freedom (DoF) floating base and 29 actuated joints in proportional-derivative (PD) position control and weighs approximately 33.3 kg. The joints include 6 DoF in each leg, 3 DoF in the waist, and 7 DoF in each arm.  The robot receives control commands every 0.02 s (50 Hz).

The skateboard is modelled as an independent object that the robot and ground can make only unilateral contact with, similar to other works \cite{thibault2024}. Like typical skateboards, the skateboard can be steered by leaning, weighs 2.08 kg and uses a 6 DoF floating base. In this model, the trucks are modelled as single DoF hinge joints with a stiffness and the wheels are free-spinning, single DoF hinge joints attached to the trucks. The contact model used for the skateboard is limited to only the deck and the wheels where the wheels are modelled as cylinders and the deck is modelled as a mesh. To be able to identify unique contact stages for the deck with the robot's feet or the ground, the deck contact mesh is segmented into three sections that include the tail, mid deck and the nose. With respect to contacts, only unilateral contacts are used between the robot's feet and the skateboard as well as the skateboard and the ground.
\subsection{Action and Observation Space}
The system uses a 29-dimensional action space composed of scaled joint position offsets added to the default riding pose as position targets for the PD actuators. The position targets commanded to the robot are clipped to remain within the joint position and velocity limits between control steps. The observation space for the actor and critic is the same except noise is added to the actor's with the critic's remaining noise free. The dimensions are 349 for the ollie and manual, and 356 for the kickflip and pop shove-it. For the specialists the observations contain robot-measurable quantities (IMU related data, joint encoder data, the previous action and joint target, the pelvis odometry and the trick command), as well as privileged data (the board pose, board velocity, board joint states, simulation contacts and forces, the stage contract and the attempt monitor). The stage contract indicates the required contacts, motions (board, pelvis and feet), and the achieved values. The attempt monitor is a state machine that keeps track of the progress of the trick, latches when trick events occur (armed, strike, flight, touchdown, settle, success or failure) and tracks timers and peak values. The student only uses the robot-measurable observations, 147 dimensions, along with a 16-slot trick one-hot. \autoref{tab:obs} summarizes the observations and whether the observation is included in the student or teacher.
\begin{table}[t]
\centering
\caption{The observations where the teacher sees every group and the student uses only robot measurable quantities.}
\label{tab:obs}
\footnotesize\setlength{\tabcolsep}{3pt}
\begin{tabular}{@{}lrcc@{}}
\toprule
Group & Dim. & Teacher & Student \\
\midrule
Gyro, gravity, joint positions/velocities & 64 & \ding{51} & \ding{51} \\
Last two actions & 58 & \ding{51} & \ding{51} \\
Command (speed, trick, stance, clock) & 10 & \ding{51} & \ding{51} \\
Pelvis pose and velocities, CoM velocity & 15 & \ding{51} & \ding{51} \\
\midrule
Board pose and motion & 34 & \ding{51} & \ding{55} \\
Feet and CoM relative to the board & 20 & \ding{51} & \ding{55} \\
Truck and wheel joint states & 12 & \ding{51} & \ding{55} \\
Stage contract (stage, contacts) & 79 & \ding{51} & \ding{55} \\
Contact flags and forces & 25 & \ding{51} & \ding{55} \\
Attempt monitor, latches, timers & 32 & \ding{51} & \ding{55} \\
Rotation state (pop shove-it, kickflip only) & 7 & \ding{51} & \ding{55} \\
\midrule
Total & 349/356 & & 147 kept \\
\bottomrule
\end{tabular}
\vspace{-1em}
\end{table}

%%%%%%%%%%%%%%%%%%%%%%%%%%%%%%%%%%%%%%%%%%%%%%%%%%%%%%%%%%%%%%%%%%%%%%%%%%%%%%%%
\section{RL SPECIALIST POLICIES}
\label{sec:specialists}
\subsection{Training Setup}
\begin{figure*}[t]
\centering
\begin{tikzpicture}[inner sep=0pt]
  \pgfmathsetlengthmacro{\lab}{3.6mm}
  \pgfmathsetlengthmacro{\cg}{0.4mm}
  \pgfmathsetlengthmacro{\bg}{2.0mm}
  \pgfmathsetlengthmacro{\rg}{0.8mm}
  \pgfmathsetlengthmacro{\fw}{(\textwidth - 2*\lab - \bg - 10*\cg)/12}
  \pgfmathsetlengthmacro{\fh}{\fw*0.80851}
  \pgfmathsetlengthmacro{\blk}{\lab + 6*\fw + 5*\cg}  
  \foreach \r/\col/\key/\c/\name in {
     0/0/ollie/trickOllie/Ollie,
     0/1/shoveit/trickShoveit/Pop Shove-it,
     1/0/kickflip/trickKickflip/Kickflip,
     1/1/manual/trickManual/Manual}{
    \pgfmathsetlengthmacro{\y}{-\r*(\fh+\rg)}
    \pgfmathsetlengthmacro{\x}{\col*(\blk+\bg)}
    \fill[\c] (\x,\y) rectangle (\x+\lab-0.4mm, \y-\fh);
    \node[rotate=90, font=\tiny\bfseries, text=white] at (\x+0.5*\lab-0.2mm, \y-0.5*\fh) {\name};
    \foreach \k in {0,...,5} {
      \node[anchor=north west] at ({\x + \lab + \k*(\fw+\cg)}, \y)
           {\includegraphics[width=\fw,height=\fh]{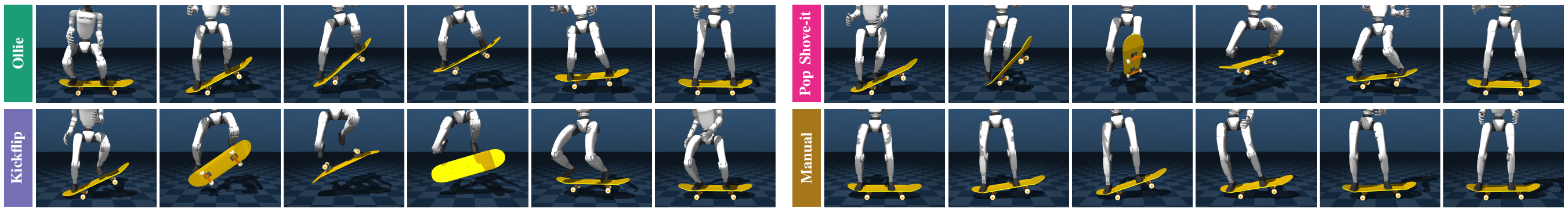}};
    }
  }
\end{tikzpicture}
\caption{Reference-free specialist rollouts where each row shows one trick from a board-level camera over time. The first motion strip shows the ollie, which is a jumping motion where the robot and skateboard briefly become airborne. The second motion strip shows the pop shove-it, which becomes airborne similar to the ollie but where the board rotates $180^\circ$ in the yaw direction. The third motion strip shows the kickflip, which is airborne like the ollie but with a $360^\circ$ roll rotation. The fourth motion strip is the manual, which is a ground trick where the robot balances over the rear wheels to lift the front wheels off the ground briefly.}
\label{fig:specialists}
\vspace{-1em}
\end{figure*}

The RL specialist trick policies are set up with the models described in \autoref{subsec:sim_model} to train with the proximal policy optimization (PPO) RL algorithm as part of MuJoCo Playground \cite{zakka2025}. Each trick is trained independently with an episode length of 4.0 s for ollies, pop shove-its and kickflips, and 4.5 s for manuals. Each episode allows for one attempt of the skateboard trick with early termination states including the torso tipping over, the pelvis below 0.38 m, the board flipped over (not during the trick), or the board more than 0.65 m away from the robot. For preliminary specialist training, all episodes start with a static riding posture. The PPO algorithm uses actor and critic multilayer perceptrons (MLPs) with 3 layers (256, 256, 128) with observation normalization, a discount factor of 0.995, a GAE weight of 0.98, 0.2 policy clipping, a learning rate of $1.0\times10^{-4}$ with an adaptive KL schedule, 8192 parallel environments, an unroll length of 64, 64 mini-batches and 4 epochs (number of updates per batch). We perform the training on an NVIDIA RTX 5090 GPU. In \autoref{tab:specialists}, the total training steps along with trick performance are summarized. \autoref{fig:specialists} shows the four tricks' foot and board behaviour at different stages.
\begin{table}[t]
\centering
\caption{The specialist performance over 64 attempts per trick where airtime and clearance are board values and rotation at touchdown is shown against its target.}
\label{tab:specialists}
\footnotesize\setlength{\tabcolsep}{3.5pt}
\begin{tabular}{@{}lcccccc@{}}
\toprule
 & Landed & Air & Clear. & Rot.\ at TD & Hold / tilt & Training \\
Trick & (/64) & (s) & (mm) & ($^\circ$, target) & (s / $^\circ$) & Steps (M) \\
\midrule
Ollie        & 63 & 0.34 & 219 & --        & --          & 550 \\
Pop shove-it & 64 & 0.34 & 241 & 190 (180) & --          & 523 \\
Kickflip     & 62 & 0.42 & 173 & 366 (360) & --          & 441 \\
Manual       & 61 & --   & --  & --        & 2.48 / 16.9 & 517 \\
\bottomrule
\end{tabular}
\vspace{-1em}
\end{table}

\subsection{Reward Formulation}
\label{subsec:rewards}
For the reward formulation of the tricks, there are many shared rewards between the individual tricks. The ollie, kickflip and pop shove-it all have very similar formulations with the exception of the kickflip and pop shove-it having extra rewards to encourage board rotation. These tricks are considered airborne tricks as all four wheels of the skateboard leave the ground and achieve a flight stage during the trick. While the formulation for the manual shares many similarities with the other tricks, it follows a slightly different reward setup since it is not an airborne trick as at least two wheels always remain in contact with the ground.
\subsubsection{Contact and Flight Stage Rewards}
The stage rewards for the contact and flight velocity are a key set of dense rewards to help provide the learning gradient towards the sequence of stages required for each trick. The stages for the airborne tricks follow a five-stage approach for contacts (see \autoref{tab:contract}): 1) `ride', where the skateboard has all four wheels on the ground and the robot is in a balanced riding posture; 2) `crouch', where the robot bends its knees in preparation for the trick; 3) `pop', where the front foot lifts off the board while the back foot kicks down on the tail, causing it to strike the ground; 4) `air', where the board leaves the ground while the feet lift in the air to allow the board to travel up or rotate during the trick; and 5) `land', where the feet make contact with the deck and the wheels of the skateboard return to the ground. The manual also uses a simpler, five-stage approach for contacts: 1) `ride', the same as the airborne tricks; 2) `shift', where weight shifts over the rear axle of the skateboard; 3) `lift', where the back foot presses down on the tail to lift the front wheels off the ground; 4) `hold', where the robot balances over the rear wheels with the front wheels in the air and without the tail touching the ground; and 5) `set down', where the pressure on the tail is released and the front wheels touch back down.
The contacts are rewarded using contact and velocity rewards depending on the stage. The contacts are rewarded as follows:
\begin{align}
r_{\text{contact}} = W_s \frac{\sum_k w_k q_k}{\sum_k w_k}, \quad
q_k = \begin{cases} c_k & \text{required}\\ 1-c_k & \text{forbidden}\end{cases}
\end{align}
\noindent where $c_k \in \{0, 1\}$ indicates a measured contact, $w_k$ is the contact weight and $W_s$ is the stage weight. Similarly, a velocity stage reward is used to reward the direction of the board (linear with respect to the world frame and angular with respect to the board frame), the robot pelvis with respect to the world frame, and the feet with respect to the board frame. The velocity reward is written as:
\begin{align}
r_{\text{velocity}} &= W_s \frac{\sum_k w_k g_k}{\sum_k w_k},\\
g_k &= \begin{cases} \mathrm{clip}\!\left(\tanh(d_k v_k/\sigma_k),0,1\right) & d_k=\pm1\\
\exp(-v_k^2/0.25) & d_k=0 \end{cases} \nonumber
\end{align}
\noindent where $v_k$ is the velocity, $d_k \in \{-1,0,1\}$ indicates the desired direction  of the velocity and $\sigma_k$ is the saturation speed. The saturation speed is set as 4 rad/s for board rotation, 1 m/s for board translation and 0.5 m/s for the robot's pelvis and feet.
The combination of these dense stage rewards encourages discovery of the complex behaviours like the skateboard pop that forces the back foot to travel down while in contact with the tail while removing contact from the board at the front foot while travelling up and toward the nose to catch the board later in the trick and the pelvis of the robot rising during the trick. These rewards are quite powerful for many skateboarding tricks because with a simple contract change the trick can be changed. For example, with the ollie changing the tail contact for the pop to use a nose contact creates a nollie. Additionally, performing the trick while leading with the right foot forward rather than the left (rolling in the opposite direction) makes it a ``switch'' trick. These contracts along with different rolling directions can also produce more variants of the trick in the same policy. The ollie was trained to produce four variants from the single specialist policy: ollie, nollie, switch ollie and switch nollie.
\begin{table}[t]
\centering
\caption{Stage contract, shown for a regular-stance ollie, pop shove-it and kickflip. Contacts are binary and labelled as: Y for contact required; N for forbidden; -- for not scored.}
\label{tab:contract}
\footnotesize\setlength{\tabcolsep}{3.2pt}
\begin{tabular}{@{}lcccccccc@{}}
\toprule
 & \multicolumn{2}{c}{Back foot on} & \multicolumn{2}{c}{Front foot on} & \multicolumn{4}{c}{Contact with floor} \\
\cmidrule(lr){2-3}\cmidrule(lr){4-5}\cmidrule(l){6-9}
Stage & Tail & Deck & Deck & Nose & Wheels & Tail & Nose & Deck \\
\midrule
Ride   & Y  & -- & Y  & -- & Y & N & N & N \\
Crouch & Y  & -- & Y  & -- & Y & N & N & N \\
Pop    & Y  & -- & -- & -- & N & Y & N & N \\
Air    & -- & -- & -- & -- & N & N & N & N \\
Land   & N  & Y  & Y  & N  & Y & N & N & N \\
\bottomrule
\end{tabular}
\end{table}
\subsubsection{Rotation Rewards}
In the case of the kickflip and pop shove-it, the board is required to rotate during the flight phase. The pop shove-it performs a $180^\circ$ yaw rotation from the scooping action of the back foot and the kickflip performs a $360^\circ$ roll rotation from the front foot kicking off the heel edge during flight. The rotation reward is defined as:
\begin{align}
r_{\text{rotation}} &= w_p\,P(\varphi_{\text{best}};\varphi^*)+ w_\omega\,u^2\,\mathrm{clip}(\omega/\omega_{\text{ref}},0,1)
\end{align}
\noindent where $P(x;\bar x)$ is the progress operator, $\varphi^*$ is the target rotation, $\varphi_{\text{best}}$ is the best running rotation, $u=\mathrm{clip}(\cos\theta_{\text{torso}},0,1)$ is the uprightness of the torso, $\omega_{\text{ref}}$ is the reference angular velocity for the trick, and $w_p$ (progress) and $w_\omega$ (spin) are weights. The progress operator is defined as: $P(x;\bar x)=\max\!\big(\mathrm{clip}(x_t/\bar x,0,1)-\mathrm{clip}(x_{t-1}/\bar x,0,1),0\big)/\Delta t $. The reward is scaled at landing by $\max\!\big(0.25, \mathrm{clip}\big((\varphi_{\text{TD}}-\varphi^*+\Delta)/\Delta,0,1\big))\big)$, for a touchdown angle of $\varphi_{\text{TD}}$ and gate ramp of $\Delta=60^\circ$ for the kickflip or $45^\circ$ for the pop shove-it.
\subsubsection{Manual Hold Rewards}
The manual is a ground trick, so it takes a different form than the other tricks and has a set of unique rewards to shape the behaviour of lifting the front wheels and balancing on the back wheels without the tail touching while rolling. The manual reward is as follows:
\begin{align}
r_{\text{manual}} &= w_l f_{\text{lift}} + w_m m_t + w_p P(t_M;T_{\text{hold}}) \\
& \quad + w_t\,m_t\,\mathrm{clip}(\theta/\theta_{\text{max}},0,1) \nonumber
\end{align}
\noindent where $m_t=\mathds{1}[\text{in manual}]$ indicates that the robot is in the manual, $t_M$ is the longest manual run, $T_{\text{hold}}=1$ s for the required time to hold the manual, $\theta_{\text{max}}=15^\circ$ is the tilt angle for the manual and $w_l$ (lift), $w_m$ (manual), $w_p$ (progress) and $w_t$ (tilt) are weights. $f_{\text{lift}}$ is the nose lift condition defined as $f_{\text{lift}} = \text{control} \cdot \text{clip}(F_{\text{back}} / 20, 0, 1) \cdot exp(-F_{\text{front}}/ 20) \cdot (1-\text{clip}(F_{\text{tail}}/100, 0, 1))$ with $F_{\text{back}}$, $F_{\text{front}}$, and $F_{\text{tail}}$ as forces with the ground for the back wheels, front wheels and tail, respectively. Note that control is a factor $[0,1]$ that is 1 when the robot is upright and centred over the board.
\subsubsection{Additional Rewards}
The dense rewards described above help discover the tricks with their complex multiple stages, but larger, sparse milestone rewards are used to incentivize the robot to attempt the trick. These milestone rewards occur only once when an event in the trick latches such as the tail strike of the board, a meaningful pop, the touchdown of the board at the end of the trick and a final success reward for riding successfully out of the trick. For a meaningful pop, the board must be airborne for 0.2 s, at a minimum board clearance of 80 mm with the robot centre of mass (CoM) rising at least 40 mm. To reward these milestones, an attempt monitor is used which is a state machine that tracks the events of the episode's attempt of the trick along with the timers and running bests. The attempt monitor runs at the simulation rate to avoid missing brief events like the tail strike, while the rewards are calculated at the control rate as usual. It is a key component for providing the milestone latches, the progress rewards, the termination condition and time windows for phases like the pop and catch. While times are monitored, timing is only imposed for lead-in events like the ride and crouch phases and helps ensure reasonable success (long enough air time or manual hold) but do not act as a reference for the pop, flight and landing which act on measured events rather than timings.

Additionally, dense rewards are used for encouraging good posture and balance for the robot. These rewards include maintaining the CoM over the board, torso upright, feet close to the deck with the board level and tracking the commanded speed. Penalties are used for heading or roll error, alignment of the robot on the board, feet sliding on the board, as well as action rate and effort regularization. Dense rewards for tracking and posture terms are weighted low from 0.25 to 2 with small regularization penalties between $-0.02$ and $-8$. One-shot bonuses are larger, ranging from 5 to 15 for the strike, pop and touchdown events and 100 for success.
%
%%%%%%%%%%%%%%%%%%%%%%%%%%%%%%%%%%%%%%%%%%%%%%%%%%%%%%%%%%%%%%%%%%%%%%%%%%%%%%%%
\section{FINE-TUNING AND DATASET GENERATION}
\begin{figure*}[t]
\centering
\begin{tikzpicture}[inner sep=0pt]
  \pgfmathsetlengthmacro{\gap}{1.2mm}
  \pgfmathsetlengthmacro{\fw}{(\textwidth - 3*\gap)/12}
  \pgfmathsetlengthmacro{\bandh}{3.2mm}
  \foreach \i/\g/\t/\ev in {
      0/0/0.40/pop,   1/0/0.50/air,   2/0/0.60/air,
      3/1/2.10/crouch,4/1/2.40/flick, 5/1/2.60/flip,  6/1/2.90/catch,
      7/2/4.60/hold,  8/2/6.00/hold,
      9/3/7.80/crouch,10/3/8.00/scoop,11/3/8.10/catch}{
    \node[anchor=south west] (f\i) at ({\i*\fw + \g*\gap}, 0)
         {\includegraphics[width=\fw,trim={0 3cm 0 1cm},clip]{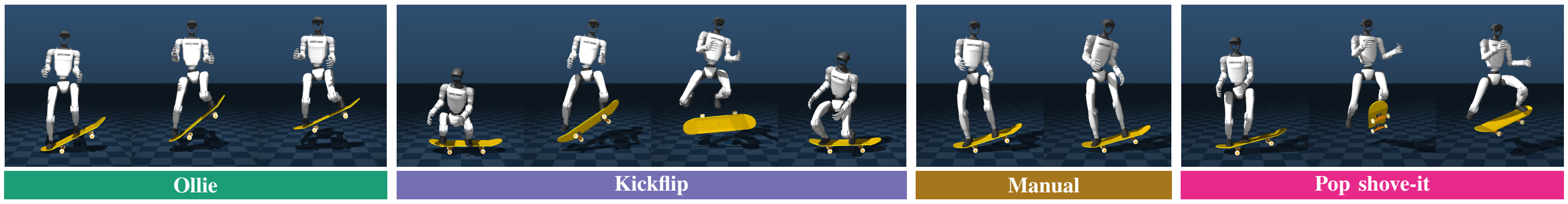}};
  }
  \foreach \a/\b/\c/\name in {0/2/trickOllie/Ollie, 3/6/trickKickflip/Kickflip,
                              7/8/trickManual/Manual, 9/11/trickShoveit/Pop shove-it}{
    \fill[\c] ([yshift=-0.5mm]f\a.south west) rectangle ([yshift=-0.5mm-\bandh]f\b.south east);
    \node[font=\scriptsize\bfseries, text=white]
         at ($([yshift=-0.5mm-0.5*\bandh]f\a.south west)!0.5!([yshift=-0.5mm-0.5*\bandh]f\b.south east)$) {\name};
  }
\end{tikzpicture}
\caption{The transformer student rides a continuous ollie to kickflip to manual to pop shove-it line using only joint, IMU and odometry inputs. The frames are shown from one line after DAgger round 12 with times from the start of the line.}
\label{fig:transformer_line}
\vspace{-1em}
\end{figure*}
\subsection{Fine-Tuning for Transitions}
\label{subsec:fine_tune}
In order for the tricks to be joined in a sequence, a fine-tuning stage is required to deal with post-landing foot stances that differ from initial state postures and faster riding. For the foot stances, a bank of reset poses from the landing of other tricks is collected and used for training where half of the resets use these stances. This allows for the tricks to hand off other stances and board states when another trick is performed immediately after. Also, when performing multiple tricks in a row, higher speed and more accurate wheel collisions are required. To facilitate this, fine-tuning for higher riding speeds and cylindrical wheels with stiffer friction are used; this is contrasted to preliminary training of the specialists which used lower speeds and spherical wheels. The simpler geometry of spherical wheels did not alter trick behaviour at low speeds but did improve training time.
\subsection{Trick Sequence Execution}
With the ability to switch between tricks, a specialist trick sequence, a trick line, can be performed as a reference that uses privileged data with the individual specialist policies. With four individual policies being used, the policy that is controlling the robot's behaviour must be switched online. To do this once a trick is performed, an event-timing approach is used where the next trick begins once the current trick has achieved a successful landing. A one-second timeout from landing is used before beginning the next trick should the current trick not produce a strictly successful landing, such as landing with undesirable foot positions or not fully upright, but the robot can still ride out of the trick. When switching to the next policy the state of the robot is directly handed over to the next trick policy without a reset and the trick command is switched. To provide a reference for comparison, a fixed trick line sequence of an ollie then kickflip then manual then pop shove-it is defined, though other sequences could be used similar to the method used in Caluwaerts et al. \cite{caluwaerts2023}. The pop shove-it is used as the last trick as the $180^\circ$ spin leaves the board reversed meaning the nose and tail are switched. While it would be possible to continue from this, the nose of a skateboard typically has a steeper angle than the tail as it helps the rider to catch the board with their front foot when performing air tricks. This geometry difference has not been trained, so it remains as the last trick.
\subsection{Rollout Generation from Specialists}
\label{subsec:rollouts}
In preparation for creating a generalist policy, training data is generated from the four specialist policies that have been developed in \autoref{sec:specialists} of this work with one specialist for each trick. These specialists are all individually trained from scratch based on the reward formulation from \autoref{subsec:rewards} with the fine-tuning stage described in \autoref{subsec:fine_tune}. Each policy has the same action and observation space (aside from seven rotation observations for the kickflip and pop shove-it) as well as the same PPO policy structure, 3 hidden layers (256, 256, 128), so specialists mainly differ in the behaviour they generate. They share many similar states since they start and end with riding, and the fine-tuning improves this alignment, with the trick command prescribing the trick to perform. Rollouts from the specialist policies are collected up to the termination of an episode whether it was successful or not. At each step, the full observation including privileged data (372 dimensions) and the resulting action are recorded. The action is then executed where Gaussian noise is added with $\sigma=0.03$ and clipped to $[-1,1]$. This produces clean expert labelled actions with data that slightly varies from the specialist teacher's path. For each episode is padded to a fixed step length (200 for the ollie, kickflip and pop shove-it, and 225 for the manual) and only the valid steps are used. In total 7.42 million steps are collected containing 8192 episodes for the ollie, manual and pop shove-it, and 16384 episodes for the kickflip as it is the most technical. 
%%%%%%%%%%%%%%%%%%%%%%%%%%%%%%%%%%%%%%%%%%%%%%%%%%%%%%%%%%%%%%%%%%%%%%%%%%%%%%%%
\section{GENERALIST TRICK LINE DISTILLATION}
\subsection{Teacher-Student Behaviour Cloning}
To create a single policy that can perform the defined trick line, the specialist policies must be distilled into a generalist policy while also removing the reliance on the privileged observations so that the behaviours only depend on the observations that are measurable by the robot. This is performed with a stage of Teacher-Student BC similar to Caluwaerts et al. \cite{caluwaerts2023}, where a causal transformer is trained as a generalist to execute trick lines. The transformer uses a decoder-only structure with a 32 control step history (0.64 s), one token per step with a linear 128-dimensional embedding and 3 pre-LayerNorm blocks with 4 attention heads of 32 dimensions each followed by a feed-forward layer (128, 512, 128) with GELU and residual connections. The final token is mapped to the output joint position targets by a linear layer (128, 29) with tanh. For comparison, a history-MLP, a common student architecture, based on the flattened 32 control step observation window with 3 layers (512, 256, 128) is also trained as a generalist policy as it matches the depth and 128 dimensional final form. Using the data from \autoref{subsec:rollouts}, both the transformer and history-MLP are trained with the student input that includes all the teacher channels and the one-hot trick command where the privileged observations are masked to zero. For BC, the mean squared error of the output 29 joint offsets with the teachers' actions is used with AdamW (learning rate of $3\times10^{-4}$, cosine decay, batch 2048) for 60K steps. At each trick change the history is reset. A key difference between the two students is that the transformer only adds a position embedding as the history grows whereas the history-MLP adds more history to the first flattened layer. From a history of 8 steps the history-MLP has more parameters so its performance is not related to a limited capacity.

\subsection{DAgger}
Given that the BC not only distills the specialist policy data into the student generalist policies but also removes the privileged observations that were a key factor for specialist training, a DAgger stage is added to improve the generalist performance. DAgger is used where the student policy is used to ride the entire trick line with the teacher relabelling the data. Similar to Ross et al. \cite{ross2011}, per step mixing is used where the teacher's action is executed at a probability, $\beta$, otherwise the student's is executed. This is performed for the first two rounds, with $\beta = 0.5$ and $0.25$ and $\beta = 0$ for the remaining rounds. A total of 12 DAgger rounds (20K steps each) are run with each round collecting 1024 full lines where the line ends at either a fall or the completion of all the tricks in the line. Should the robot fall during one trick, the next trick is started from another successful line's state. The dataset used is cumulative, adding to the original BC dataset of 7.42 million steps by ${\sim}0.4$ million steps each round.
%
%%%%%%%%%%%%%%%%%%%%%%%%%%%%%%%%%%%%%%%%%%%%%%%%%%%%%%%%%%%%%%%%%%%%%%%%%%%%%%%%
\section{RESULTS AND DISCUSSION}
\subsection{Specialist Policy Performance}
The specialist policy performance is summarized in \autoref{tab:specialists}. All tricks achieve a landing success rate above 95\%, with airborne tricks spending 0.34 s or more in the air and achieving an average clearance of at least 173 mm. The manual was held for an average of 2.48 s at a tilt angle of $16.9^\circ$. A successful landing is measured as completing the trick with strict success or riding out for 1 s after landing with the additional board rotation criteria of $\pm20^\circ$ for the kickflip and pop shove-it. Each policy requires approximately 500 million training steps to achieve successful performance. While it is the simplest airborne trick to learn, the ollie requires the most training because the policy learns to perform the four variations: ollie, nollie, switch ollie and switch nollie. The challenge involves using opposite feet for popping the board and catching it mid-air along with the slight variation in tail and nose geometry.
\newcommand{\rng}[1]{{\scriptsize\,(#1)}}
\begin{table}[t]
\centering
\caption{History-window ablation after 12 rounds of DAgger, where $K$ is the history length in control steps (seconds in brackets). Full lines completed (\%) and line score (fraction of the four tricks landed) are the mean of 3 seeds of 256 lines each, with the min-max over seeds in brackets. The privileged specialists act as a performance reference.}
\label{tab:context}
\footnotesize\setlength{\tabcolsep}{2.4pt}
\begin{tabular}{@{}lcccccc@{}}
\toprule
 & \multicolumn{3}{c}{Transformer} & \multicolumn{3}{c}{History-MLP} \\
\cmidrule(lr){2-4}\cmidrule(l){5-7}
$K$ (s) & Lines (\%) & Score & Params & Lines (\%) & Score & Params \\
\midrule
2 (0.04)  & \textbf{28.0}\rng{25.4--29.7} & \textbf{0.573} & 0.62M & 10.8\rng{10.2--11.7} & 0.476 & 0.34M \\
4 (0.08)  & \textbf{29.4}\rng{25.0--35.9} & \textbf{0.608} & 0.62M & 16.1\rng{13.7--18.4} & 0.512 & 0.50M \\
8 (0.16)  & \textbf{35.9}\rng{34.8--37.5} & \textbf{0.626} & 0.62M & 17.8\rng{16.0--19.9} & 0.516 & 0.84M \\
16 (0.32) & \textbf{40.6}\rng{38.7--42.6} & \textbf{0.670} & 0.62M & 23.3\rng{21.1--26.2} & 0.565 & 1.50M \\
32 (0.64) & \textbf{40.0}\rng{37.9--43.4} & \textbf{0.682} & 0.62M & 18.1\rng{14.8--21.1} & 0.520 & 2.84M \\
64 (1.28) & \textbf{42.1}\rng{40.2--45.7} & \textbf{0.684} & 0.63M & 24.5\rng{24.2--24.6} & 0.564 & 5.51M \\
\midrule
\multicolumn{7}{@{}l}{\textit{Privileged specialists (reference):} 85.5\% full lines, score 0.930} \\
\bottomrule
\end{tabular}
\vspace{-1em}
\end{table}
\subsection{Generalist Policy Performance}
For generalist performance, the trick lines are measured based on the number of lines that successfully complete the four tricks in the line and the score of the line, for 3 random seeds of 256 lines each. The score is a metric between 0 and 1 that represents the fraction of tricks successfully landed, with each successful trick adding 0.25 to the score for a score of 1.0 for a successful line. The results for the transformer and the history-MLP after 12 rounds of DAgger are shown in \autoref{tab:context} for history windows ranging from 2 (0.04 s) to 64 (1.28 s) as well as the number of parameters required for the generalist. Overall, the transformer outperforms the history-MLP in terms of full lines completed and line score with the both converging around a history of 16 steps reaching approximately 40\% success for full lines and a line score of 0.67 compared to the 23\% and 0.57 for the history-MLP. The reason for this convergence is that history of the board pop and touchdown are the main events that are needed to improve the performance, which is within the 0.32 s history. However, the privileged specialists reach 85.5\% full lines and a score of 0.93 because they use the full privileged observations rather than only the robot-measurable ones of the generalist. For the transformer, the number of parameters used is roughly constant at approximately 0.62 million whereas for the history-MLP they grow from 0.34 million at a history of 2 to 5.51 million at a history of 64. Even with a smaller history of 8 they exceed the transformer's model size because of the flattened history representation of the history-MLP.

\begin{figure}[t]
\centering
\includegraphics[width=\columnwidth]{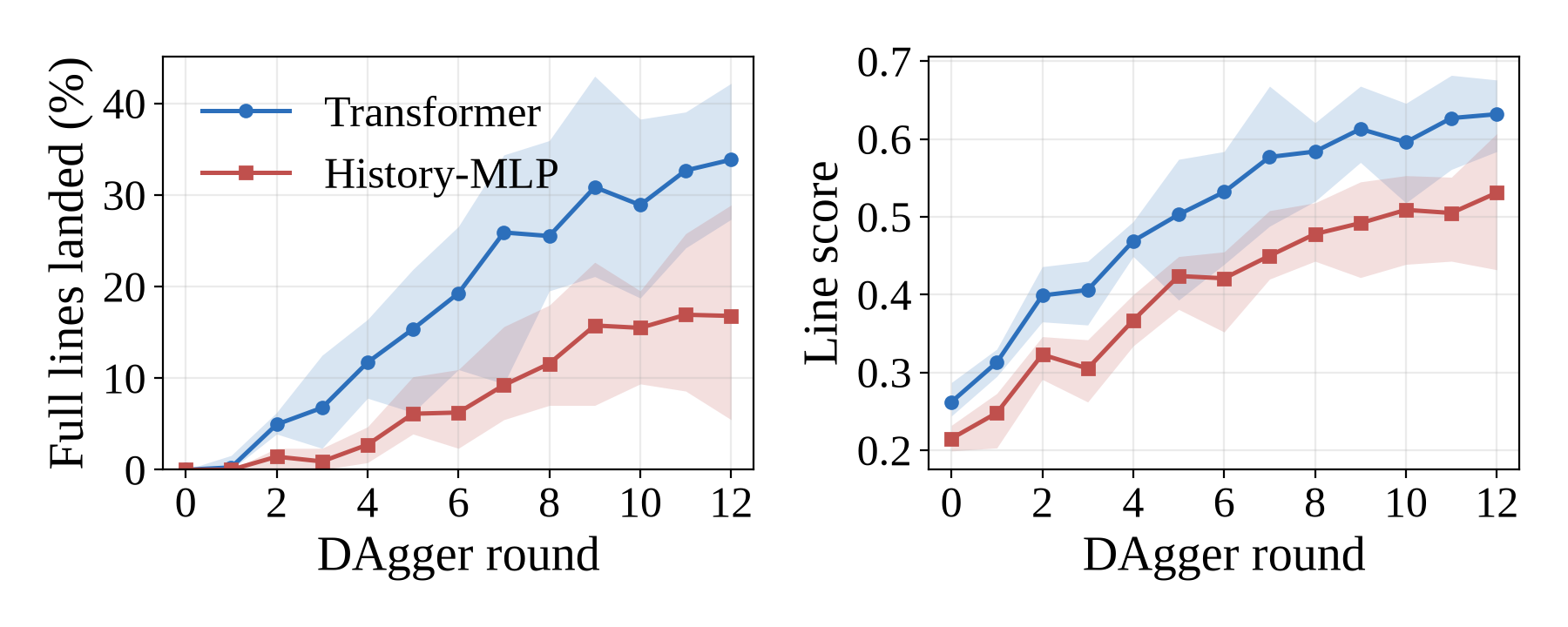}
\caption{DAgger progression for the transformer (blue) and history-MLP (red) students, from behaviour cloning (round 0) to round 12 with full lines landed (left) and line score (right) for the mean over the six history windows ($K = 2$--$64$) with bands showing the range over windows.}
\label{fig:dagger}
\vspace{-1em}
\end{figure}

In \autoref{fig:dagger}, the 12 DAgger rounds are shown where round 0 is the result from BC and the line represents the mean for the 6 history windows measured. It can be seen that the transformer outperforms the history-MLP in both the percentage of full lines and line score over the 12 rounds, with results beginning to converge around round 12. It is also worth noting that while some success for landing tricks is obtained for both generalists after BC (line scores of 0.2--0.3) no full lines are landed without at least one round of DAgger thus making this an essential pipeline stage for improving the generalist performance. \autoref{fig:transformer_line} shows a complete line from the transformer generalist with a history window of 32 steps. In comparison to the history-MLP the motion is smoother with better posture and involves fewer sporadic or jittery motions.
\subsection{Limitations}
While the generalists do learn to complete full lines with only robot-measurable observations, pure proprioception limits how well the robot can see and sense the board. Human skateboarders use a combination of vision and foot force sensing to keep track of the board's behaviour during riding and tricks. The G1 lacks both a vision system that can view the skateboard, and force-sensing in the feet; therefore it is limited to a purely proprioceptive approach. Both an improved vision system and contact sensors would improve the behaviour; however, proprioception has proven to be sufficient for object sensing in other works \cite{bhatt2026,bhatt2026a}. Alternatively, adding an IMU to the skateboard improves the full line completion to 57.8\% and a line score of 0.775. In order to transfer this work to hardware, domain randomization to compensate for robot latency and actuator behaviour as well as skateboard modelling differences, a state estimation for the pelvis and centre of mass velocities and identification of skateboard parameters would all prove useful.
%%%%%%%%%%%%%%%%%%%%%%%%%%%%%%%%%%%%%%%%%%%%%%%%%%%%%%%%%%%%%%%%%%%%%%%%%%%%%%%%
\section{CONCLUSION}
This work presents a pipeline for learning contact-rich skateboarding tricks that can be distilled into a generalist policy using only proprioception to ride a trick line sequence (ollie, kickflip, manual and pop shove-it). By learning the specialist skills for each trick with privileged data, rollouts can be used to train a causal transformer using Teacher-Student behaviour cloning followed by a DAgger stage to teach a policy that could be deployed on a robot with only on-board sensing. This pipeline can extend to other common humanoid loco-manipulation problems involving multi-contact, sequential skills as much of the design is not specific to skateboarding.
Several avenues for future work include incorporating perception to learn to ride a skatepark where tricks could be performed at the various features, learning other complex tricks such as other flip tricks and grinds, as well as learning bails to fall more safely.
%
%%%%%%%%%%%%%%%%%%%%%%%%%%%%%%%%%%%%%%%%%%%%%%%%%%%%%%%%%%%%%%%%%%%%%%%%%%%%%%%%
\section*{ACKNOWLEDGEMENT}
We acknowledge the support of the Natural Sciences and Engineering Research Council of Canada, the Tri-Agency Canada Excellence Research Chair Program, the University of Waterloo, and the Karlsruhe Institute of Technology.
%%%%%%%%%%%%%%%%%%%%%%%%%%%%%%%%%%%%%%%%%%%%%%%%%%%%%%%%%%%%%%%%%%%%%%%%%%%%%%%%
\bibliographystyle{./IEEEtran} % use IEEEtran.bst style
\bibliography{./IEEEabrv,./main}
\end{document}